\documentclass[letterpaper,10pt,conference]{ieeeconf}

\usepackage{amsmath,amssymb}

\usepackage{amsthm}
\usepackage{cite}
\usepackage{graphicx}
\usepackage{booktabs}
\usepackage{tikz}
\usetikzlibrary{shapes.geometric}
\usepackage{url}
\usepackage[colorlinks=true,linkcolor=black,citecolor=black,urlcolor=black]{hyperref}

\newcommand{\goal}{g}
\newcommand{\geo}[2]{d_{\mathrm{geo}}(#1,\,#2)}
\newcommand{\dhat}{\hat{d}}
\newcommand{\pest}{\hat{p}}
\newcommand{\ghat}{\hat{g}}
\newcommand{\that}{\hat{t}}
\newcommand{\tstar}{t^{*}}
\newcommand{\Op}{O_p}
\newcommand{\Od}{O_d}
\newcommand{\Ds}{D^{*}}
\newcommand{\Spearman}{\operatorname{Spearman}}
\newcommand{\norm}[1]{\left\lVert #1 \right\rVert}
\DeclareMathOperator{\argmin}{arg\,min}

\newcommand{\overrideIEEEmargins}{}

\newtheorem{lem}{Lemma}
\newtheorem{prop}{Proposition}
\newtheorem{thm}{Theorem}

\title{Which Errors Change the Stop?\\
Exact Stopping Diagnostics for\\
Vision-and-Language Navigation}

\author{Shilin Zhang\\
North China University of Technology, Beijing, China\\
\texttt{zhangshilin@ncut.edu.cn}}

\makeatletter
\renewcommand{\@biblabel}[1]{[#1]\hfill}
\makeatother
\let\oldthebibliography\thebibliography
\renewcommand{\thebibliography}[1]{%
  \oldthebibliography{#1}%
  \scriptsize
  \setlength{\itemsep}{0pt}\setlength{\parsep}{0pt}\setlength{\parskip}{0pt}}

\begin{document}
\maketitle

\begin{abstract}
When should a robot executing a natural-language route instruction stop, and which errors change that decision? We audit the stop on fixed trajectories with a per-episode ledger that separates three failures: never entering the success region, entering but stopping outside, and stopping inside after traveling too far. On Room-Across-Room demonstrations the terminal clause does not improve endpoint retrieval and an explicit-landmark query does not rescue it, so the bottleneck lies in the retrieval protocol rather than the wording. The success-rate and SPL losses decompose exactly per episode: monotone distance error leaves the offline argmin stop unchanged, while $13\%$ scale underestimation collapses a causal threshold from $129$ to $20$ stopped successes on the same $154$ trajectories. We characterize the scales at which a threshold stops correctly: they form a union of intervals, nonempty if and only if the estimated argmin lies inside the success region. On the six feasible closed-loop rollouts the admissible bands are $3$--$7\%$ wide and disjoint, so no global scale serves all episodes, and a learned estimate loses eleven points under per-scene calibration. Displacing the goal by $\varepsilon$ shortens the stop by $\varepsilon$, leaving a repairable horizon of $0.29$~m against a measured retrieval error of $12.9$~m. The audit separates rank fidelity from deployable stopping and gives exact bookkeeping for the last decision of every VLN episode.

\end{abstract}

\section{Introduction}
\label{sec:intro}

Success rate and SPL reduce every VLN episode to a single judgment about the final position: whether the agent stopped inside the goal radius~\cite{anderson2018r2r}. That judgment compares an estimated distance to an estimated goal against a fixed threshold, so a stop is an event in a distance sequence rather than a property of a whole trajectory. Existing stop modules and progress monitors improve that event~\cite{ma2019selfmonitoring,xiang2020learningtostop}; what remains unseparated is which incoming error moves it, and by how much.

\begin{quote}
\emph{Holding the trajectory and the rule inputs fixed, which goal, pose or scale errors push the first STOP outside the success region, and which are absorbed by the stopping rule?}
\end{quote}

The distinction is operational rather than rhetorical: an error that only reorders candidates leaves ranking diagnostics sufficient, whereas an error that crosses the success boundary leaves those diagnostics looking excellent while the stop fails. Section~\ref{sec:theory} makes this a per-episode property: each trajectory admits an explicit set of distance scales that stop correctly, and on some trajectories that set is empty, so no recalibration of the threshold can help.

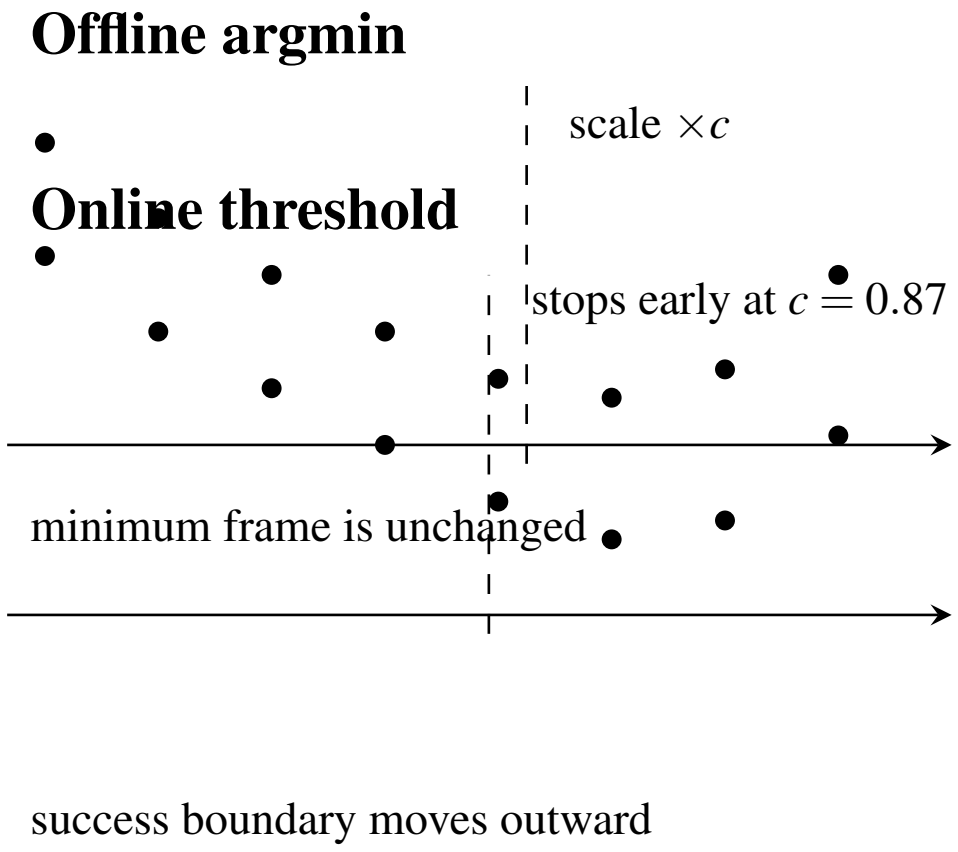
\begin{figure}[t]
\centering
\resizebox{0.82\columnwidth}{!}{%
\begin{tikzpicture}[>=stealth,font=\small]
\draw[->] (0,0) -- (5.0,0);
\foreach \x/\y in {0.2/1.6,0.8/1.2,1.4/0.9,2.0/0.6,2.6/0.35,3.2/0.25,3.8/0.4,4.4/0.9}
  \fill (\x,\y) circle (1.5pt);
\draw[dashed] (2.75,-0.1) -- (2.75,1.9);
\node[align=left,anchor=west] at (0.0,2.15) {\textbf{Offline argmin}};
\node[anchor=west,font=\scriptsize] at (2.85,1.7) {scale $\times c$};
\node[anchor=west,font=\scriptsize] at (0.0,-0.45) {minimum frame is unchanged};
\draw[->] (0,-0.9) -- (5.0,-0.9);
\foreach \x/\y in {0.2/1.9,0.8/1.5,1.4/1.2,2.0/0.9,2.6/0.6,3.2/0.4,3.8/0.5,4.4/0.95}
  \fill (\x,\y-0.9) circle (1.5pt);
\draw[dashed] (2.55,-1.0) -- (2.55,0.9);
\node[align=left,anchor=west] at (0.0,1.25) {\textbf{Online threshold}};
\node[anchor=west,font=\scriptsize] at (2.65,0.75) {stops early at $c=0.87$};
\node[anchor=west,font=\scriptsize] at (0.0,-2.0) {success boundary moves outward};
\end{tikzpicture}}
\caption{A monotone distance error preserves the offline minimum but can move an online threshold across the success boundary: on the same $154$ trajectories, stopped successes fall from $129/154$ at $c=1.00$ to $20/154$ at $c=0.87$.}
\label{fig:stoprule}
\end{figure}

We examine this with three instruments. (i)~A controlled identifiability test on Room-Across-Room (RxR) demonstrations~\cite{ku2020rxr}: the terminal clause does not improve retrieval (clause alone $15.77$ m versus random $14.85$ m), but only $59.4\%$ of the $32$ diagnostic candidate pools contain an endpoint within $3$~m, so the null is partly a retrieval-ceiling effect; an explicit-landmark control fails to rescue it. (ii)~Exact SR/SPL stopping identities at zero measured deviation from integer stop counts: monotone error preserves the offline argmin, while $13\%$ scale underestimation collapses a causal threshold from $129$ to $20$ stopped successes of $154$ (Figure~\ref{fig:stoprule}); a margin theorem gives a sufficient condition, and global rank agreement predicts better. (iii)~A STOP-replay audit on $13$ closed-loop follower rollouts: the identity holds with a nonzero loss assigned frame by frame to four early argmin stops ($10/13\to6/13$), while the threshold fires on $4,2,1,0$ rollouts and lands inside the success region on $2,0,0,0$ at $c=0.87,1.00,1.10,1.15$; at $c\ge0.93$ it rescues none of the ten episodes the native stop gets right and harms all ten. Proposition~\ref{prop:band} predicts these landings from a per-trajectory union of scale intervals, empty exactly when the estimated argmin falls outside the success region. A grounding rule on fixed RxR rollouts yields SPL $0.230$ against the native $0.253$, locating the deployable bottleneck at goal retrieval.

The contribution is an audit, not a stopper: a controlled endpoint-cue diagnostic with a candidate-pool coverage check and a landmark control, exact SR and SPL identities with a first-trigger taxonomy and a margin theorem, a per-episode ledger whose STOP replay separates real trigger events from fallback accounting, and an auxiliary bound on shared linear scores, which cannot supply the missing goal scale.

\section{Related Work}
\label{sec:related}

\paragraph{Route-description VLN and stopping.}
Room-to-Room established the standard route-description task on Matterport3D~\cite{anderson2018r2r,Matterport3D}, and VLN-CE removed the navigation graph for continuous control~\cite{krantz2020vlnce}. Agents have since grown from cross-modal attention with explicit progress monitors~\cite{hong2020sub} to topological planners~\cite{an2023etpnav}, video-based vision-language models~\cite{zhang2024navid}, and instruction-landmark planners~\cite{fildnav2026}, with continuous-environment transfer studied explicitly~\cite{hong2022bridging}. Stopping itself has been modeled directly: \emph{Learning to Stop} trains a dedicated STOP decision separate from movement~\cite{xiang2020learningtostop}, and Self-Monitoring~\cite{ma2019selfmonitoring} grounds progress estimation. These works learn a better stopper; none asks, on the same trajectory and with comparable inputs, which error (goal, pose, or scale) changes the termination decision. That is our object: an exact per-episode audit of the stop decision, not a new stopper.

\paragraph{Evaluation criteria for navigation.}
Success rate and SPL are the accepted embodied-navigation metrics~\cite{anderson2018evaluation}, analyzed for oracle comparability, ambiguity, and trajectory efficiency~\cite{zhao2021evaluation}; a parallel line asks whether evaluation itself is trustworthy~\cite{kadian2020sim2real,wen2025ovlmap}. Our object is the binary stop decision at the success boundary, where we add an exact decomposition: given a fixed path, success loss is the indicator that the endpoint gap reaches the success margin, and SPL loss adds the late-stop efficiency ratio. Neither expression contains localization RMSE, which is why monotone localization errors leave the metrics unchanged while threshold stopping, unlike argmin, stays sensitive to scale calibration.

\paragraph{Goal conditioning and shared scoring scales.}
Goal-conditioned navigation represents a target as an explicit state or embedding and learns a shared value over candidates; in route-description VLN no target is given, so a learned scorer must supply a scale that transfers across scenes. CLIP~\cite{radford2021clip} and a compact BERT encoder~\cite{wang2020minilm} both fail to recover endpoint identity, while geometry supplies the scale once the goal is known. We use Habitat~\cite{savva2019habitat} and a PyBullet backend on the same meshes, with an ORB and PnP front end inspired by ORB-SLAM3~\cite{campos2021orslam3} as an independent localization check.

\section{Problem Formulation and Theory}
\label{sec:theory}

\subsection{Candidate stops and official success}

An episode provides a language instruction $I$, a candidate trajectory $x_1,\ldots,x_T$, and a goal $\goal$. We use the navigation-mesh shortest-path distance $\geo(x,y)$ on the Matterport3D graph. For frame $t$,
\begin{equation}
d_t=\geo(x_t,\goal),\qquad
\dhat_t=\geo(\pest_t,\ghat),
\end{equation}
where $\pest_t$ is the odometric pose and $\ghat$ the believed goal. Success uses the official strict radius $\tau=3$ m with success set $G=\{t:d_t<\tau\}$, $d_{\min}=\min_t d_t$, and $\Delta=d_{\that}-d_{\min}$. Let $L(t)$ be the traveled path length and $S_0=\geo(x_1,\goal)$ the numerator of official SPL.

Three stopping rules are compared. The oracle chooses $\tstar=\argmin_t d_t$ and is inadmissible online. The offline rule chooses $\that=\argmin_t\dhat_t$; it is a diagnostic using the whole trajectory, not a deployable policy. The causal threshold rule stops at the first $t$ with $c\,\dhat_t\le\tau$; under scale error $c<1$ it fires when $d_t\le\tau/c$, so $c=0.87$ exposes $3.00\le d_t\le3.45$~m. A step that skips that band still succeeds, so the collapse below is an observation, not a claim about every path.

\subsection{Endpoint cues are a controlled identifiability question}

The testable claim is narrow: the terminal clause should add endpoint information beyond the route body. Under a referring expression, retrieval should improve from the body alone to the clause alone; under a route program the two should not differ once the body is present. Section~\ref{sec:res-c1} evaluates this with text-only and text-plus-observation queries, a same-scene candidate set, and a random baseline.

\subsection{Order fidelity predicts rank agreement, not stopping directly}

For each frame let $s_t$ be a scorer output and $p_t$ a progress label antitone in $d_t$. Define
\begin{align}
\Op &= -\Spearman(\dhat,p), &
\Od &= \Spearman(d,\dhat), \nonumber \\
\Ds &= -\Spearman(s,\dhat), &
\rho &= \Spearman(s,p).
\end{align}
The quantity entering the rank algebra is $\Op$, because $\Od=1$ does not imply $\Op=1$ when the reference path detours.

\begin{lem}[Exact monotone case]
If $s$ is a strictly decreasing function of $\dhat$ alone, then $\rho=\Op$.
\end{lem}
\begin{proof}
$s$ monotone decreasing in $\dhat$ implies $\mathrm{rank}(s)=-\mathrm{rank}(\dhat)$, hence $\rho=-\Spearman(\dhat,p)=\Op$.
\end{proof}

\begin{prop}[Order-fidelity bound]
For every non-degenerate episode,
\begin{equation}
\rho \ge \Ds\,\Op-\sqrt{(1-{\Ds}^2)(1-\Op^2)} .
\label{eq:orderbound}
\end{equation}
\end{prop}
\begin{proof}
Center and unit-normalize the rank vectors of $p,\dhat,s$ as $g,r,t$, and set $u=-r$. Then $\Op=\langle g,u\rangle$ and $\Ds=\langle t,u\rangle$. Write $g=\Op u+\sqrt{1-\Op^2}\,g_\perp$ and $t=\Ds u+\sqrt{1-{\Ds}^2}\,t_\perp$ with $g_\perp,t_\perp\perp u$. Their inner product gives $\rho=\Ds\Op+\sqrt{(1-{\Ds}^2)(1-\Op^2)}\langle t_\perp,g_\perp\rangle$, and Cauchy--Schwarz yields \eqref{eq:orderbound}.
\end{proof}

Equation~\eqref{eq:orderbound} constrains score-rank agreement but says nothing about whether a stop lies inside the success region; we use it as an auxiliary diagnostic.

\subsection{Exact SR and SPL stopping identities}

Let $t_{\mathrm{SPL}}=\min\{t:t\in G\}$ be the earliest successful frame, which maximizes $\tau$-constrained SPL among all candidate stops since $L(t)$ increases along the trajectory. Write $o=S_0/\max(L(t_{\mathrm{SPL}}),S_0)$ when $G\neq\emptyset$ and $o=0$ otherwise; set $a=\mathbf{1}[G\neq\emptyset]$, $b=\mathbf{1}[d_{\that}\ge\tau]$, and $r=S_0/\max(L(\that),S_0)$.

\begin{thm}[SR identity under strict success]
For either stopping rule,
\begin{equation}
\mathrm{SR}_{\mathrm{orac}}-\mathrm{SR}_{\mathrm{est}}
=\mathbf{1}[d_{\min}<\tau]\;\mathbf{1}[\Delta\ge \tau-d_{\min}] .
\label{eq:sr_id}
\end{equation}
\end{thm}
\begin{proof}
If $G=\emptyset$, both successes are zero and the first indicator vanishes. If $G\neq\emptyset$, the oracle succeeds and the estimate fails exactly when $d_{\that}\ge\tau$, which is $\Delta\ge\tau-d_{\min}$.
\end{proof}

\begin{thm}[SPL regret against the SPL-optimal stop]
For either stopping rule,
\begin{equation}
\mathrm{SPL}_{\mathrm{orac}}-\mathrm{SPL}_{\mathrm{est}}
= a\,b\,o + a\,(1-b)\,(o-r).
\label{eq:spl_id}
\end{equation}
\end{thm}
\begin{proof}
The first term is the case where the estimate misses the success region. The second is the path-efficiency regret when both stops succeed. Because $t_{\mathrm{SPL}}$ is the earliest successful frame and $L$ is nondecreasing, $o\ge S_0/\max(L(\that),S_0)$, so regret is nonnegative.
\end{proof}

Both identities use the same geodesic distance, strict threshold, and candidate trajectory for oracle and estimate, replacing the earlier Euclidean, non-strict, nearest-frame formulation.

\subsection{Boundary interval guarantees the stop}

Let $d_F=\min_{t\notin G}d_t$ be the closest failing true distance, $d_*=\min_{t\in G}d_t$ the closest successful distance, and $e=\max_t|\dhat_t-d_t|$ the uniform absolute distance error. The following tightens the classical margin stated with the farthest successful frame $d_S=\max_{t\in G}d_t$.

\begin{thm}[Nearest-success margin]
Assume $G\neq\emptyset$, its complement is nonempty, and $|\dhat_t-d_t|\le e$ for all $t$. If $d_F-d_*>2e$, then at least one successful frame is ranked ahead of every failing frame by $\dhat$; consequently $\argmin_t\dhat_t\in G$.
\end{thm}
\begin{proof}
For $u_*\in\argmin_{t\in G}d_t$ and any $t\notin G$, $\dhat_t\ge d_t-e\ge d_F-e>d_*+e\ge\dhat_{u_*}$, so $u_*$ precedes every failing frame.
\end{proof}

Since $d_*\le d_S$ the condition is weaker than the classical $d_F-d_S>2e$, and it remains sufficient rather than statistical: it needs $G$ and $e$, which an online agent does not know, so we use it only to audit offline separability. Note also that when $d_{\min}<\tau$ the gap event $\Delta\ge\tau-d_{\min}$ is equivalent to $\dhat\ge\tau$, i.e.\ exactly the observed stop failure; our tables report that decomposition directly.

\subsection{First trigger of a causal threshold}

For an online rule let $T_c=\inf\{t: c\,\dhat_t\le\tau\}$, with $T_c=\infty$ if no such $t$. $T_c$ partitions each trajectory into four events: \emph{early misfire} (before the first entry into $G$), \emph{correct stop} (inside $G$), \emph{missed window}, and \emph{never fires}. Two estimators with identical rank ordering differ in $T_c$ purely through distance calibration, the deployable failure mode that rank fidelity does not see; a silent rule has no stop at all, so pure and mixed accounting are reported separately.

\begin{prop}[Correct-stop scale set]
\label{prop:band}
Assume $\dhat_t>0$ and let $m_{t-1}=\min_{u<t}\dhat_u$ with $m_0=\infty$. Frame $t$ is the first trigger at scale $c$ if and only if $\tau/m_{t-1}<c\le\tau/\dhat_t$; hence the scales at which the rule stops inside $G$ are
\begin{equation}
C(\tau)=\bigcup_{t:\,d_t<\tau}\left(\tau/m_{t-1},\ \tau/\dhat_t\right].
\label{eq:cset}
\end{equation}
\end{prop}

Three consequences. (i) $C(\tau)$ is a union of intervals, so SR need not be monotone in $c$: raising $c$ can leave one successful band and enter another. (ii) $C(\tau)=\emptyset$ exactly when $\argmin_t\dhat_t$ lies outside $G$: every earlier fire is then a misfire and every later one has already passed the minimum, so \emph{no} monotone rescaling can rescue the episode and the estimator must change; whether recalibration can help at all is then a per-episode test. (iii) As $c\to0^+$ the trigger collapses onto the argmin frame, so $C(\tau)$ is exactly the set of scales that beat the offline argmin. Since \eqref{eq:cset} is constructive, agreement with a measured sweep is an implementation check; the falsifiable content is (ii) and the width of the bands. Separately, for unit progress directions $w_s$ with mean $\mu$, any linear scorer with $\norm{v}\le1$ has $K^{-1}\sum_s\langle v,w_s\rangle\le\norm{\mu}$ by Cauchy--Schwarz, which bounds mean cosine only.

\section{Experimental Setup}
\label{sec:setup}

\paragraph{Data and candidate trajectories.}
The main study uses R2R val-unseen: 1839 episodes in 11 Matterport3D scenes~\cite{anderson2018r2r,Matterport3D}. For localization experiments we sample 60 or 200 episodes with a fixed seed and resample reference paths at $0.25$ m; the agent stays on the reference path and chooses a stopping frame, isolating endpoint identification from navigation.

\paragraph{Official distance and metrics.}
All stopping results use navigation-mesh shortest-path distance $\geo(\cdot,\cdot)$, strict success $d<3$ m, SPL with numerator $S_0=\geo(x_1,\goal)$, oracle SR as the nearest frame, and oracle SPL as the earliest successful frame. Identities are checked per episode before aggregation.

\paragraph{Rendering and localization.}
Habitat~\cite{savva2019habitat} renders 640 $\times$ 480 RGB-D with horizontal field of view $90^{\circ}$. We run dense point-to-plane ICP and an ORB plus PnP/RANSAC front end matching the ORB-SLAM3 front end~\cite{campos2021orslam3}. Depth noise follows $\sigma(z)=a z^2$. Estimated trajectories are aligned once by SE(3) Umeyama alignment~\cite{umeyama1991least}, fitted on the full trajectories and used only for offline comparison; the consequence for the follower tier is stated in Section~\ref{sec:res-robust}.

\paragraph{Second renderer.}
iGibson assets are hosted on a blocked storage domain, so we use its PyBullet physics and sensor kernel on the same MP3D meshes with unchanged scripts.

\paragraph{Controlled language diagnostic.}
We use 140 indexed RxR-CE val-unseen demonstrations with rendered frame sequences~\cite{ku2020rxr}. After filtering, 52 episodes remain. Retrieval uses the 32 episodes with at least five same-scene candidates and a finite candidate geodesic; the online table omits the finiteness filter and uses 33 episodes (11/8/6/8 across four scenes). We compare the full instruction, the instruction without its terminal clause, the clause alone, instruction plus initial view, and initial view alone. Same-endpoint groups are excluded from the candidate pool.

\paragraph{Causal stopping rollouts.}
The same RxR demonstrations provide fixed trajectories; stopping rules see only current and past frames, and language-retrieved endpoints come from other episodes in the same scene. Online SR is an equal-weight macro-average over four scenes, not a ratio over a single $32$-episode denominator.

\paragraph{Closed-loop follower rollouts.}
The policy-rollout tier uses $20$ seeded greedy shortest-path follower episodes on one HSSD scene, of which $13$ reach a frame with finite remaining distance and valid odometry; the other $7$ are excluded for no path or fewer than four tracked frames, with the exclusion rule fixed before evaluation. The follower executes $0.25$~m translations and $15^{\circ}$ turns and chooses its own STOP when within $3$~m of the goal. Success judging uses recomputed navigation-mesh geodesics (verified per frame against the exported generator distances); the rule input is the exported estimated Euclidean distance. SPL's $S_0$ is recomputed on the same navmesh and matches the exported values exactly.

\paragraph{Episode ledger and no-trigger accounting.}
For every episode and rule we record the trajectory source, native and rule-specific STOP frames, trigger status ($T_c$ finite or $\infty$), true remaining distance at each candidate stop, $S_0$, traveled length and exclusion flags, and aggregate them with one script. Threshold rules are scored two ways: \emph{pure} (a silent rule never stops, SR credit $0$) and \emph{mixed} (the native STOP takes over \emph{only} when the rule is silent; a fired rule keeps its own stop). We report fires, landings and fallback separately because SR alone confounds them.

\paragraph{Language encoders and grounding.}
We use CLIP ViT-B/32~\cite{radford2021clip} and a six-layer MiniLM encoder~\cite{wang2020minilm}. Main-study goal estimates come from leave-one-out instruction retrieval inside val-unseen. Success is always judged against the true goal.

\section{Results}
\label{sec:results}

\subsection{Controlled endpoint cues do not identify the goal}
\label{sec:res-c1}

Table~\ref{tab:cues} reports the RxR controlled diagnostic on 32 episodes with a median of seven same-scene candidates per query. Removing the terminal clause leaves the median geodesic retrieval error essentially unchanged, from $12.94$ m to $12.84$ m; recomputed per episode, the paired full-minus-no-tail median is $0.00$~m ($30$ of $32$ episodes retrieve the same candidate, $2$ improve without the clause), so the two group medians differ by $0.10$ m without any within-episode gain. That clause alone is worse than the random baseline ($15.77$ versus $14.85$~m), the initial view adds nothing ($13.10$~m), and every text variant places the endpoint inside $3$~m in only $9.4\%$ of episodes against $12.5\%$ for the view alone, with overlapping intervals.

Before attributing the null to language, we audited the pool on the same $32$ episodes: $19$ ($59.4\%$) contain a same-scene candidate within $3$~m of the true goal. On those $19$ retrieval stays poor ($11.14$~m median, $15.8\%$ inside, identical with and without the terminal clause); on the other $13$ no query can succeed ($0\%$ inside). The ceiling is the candidate set, not the instruction. A paraphrase control separates cue-reading from ambiguity: querying only the landmark nouns present in the terminal clause (at most two, generic route words excluded) as ``The destination is beside the $L_1$ and the $L_2$.'' reaches $12.59$~m and $10.5\%$ on the $19$ instructions that name a landmark, indistinguishable from the full instruction ($13.05$~m, $10.5\%$; paired median $-0.24$~m, interval $-10.31$ to $0.00$), and degrades to $21.85$~m and $0\%$ where no landmark noun exists. Writing the landmark out does not rescue retrieval, so

\begin{table}[t]
\centering
\caption{Controlled endpoint-cue diagnostic on RxR val-unseen ($n=32$). Distance is navigation-mesh geodesic error to the true goal.}
\label{tab:cues}
\footnotesize
\begin{tabular}{lcc}
\toprule
Query & Median error (m) & Inside $3$ m \\
\midrule
Full instruction & $12.94$ & $9.4\%$ \\
Without terminal clause & $12.84$ & $9.4\%$ \\
Terminal clause only & $15.77$ & $9.4\%$ \\
Full instruction + initial view & $13.10$ & $9.4\%$ \\
Initial view only & $12.80$ & $12.5\%$ \\
Random same-scene endpoint & $14.85$ & -- \\
\bottomrule
\end{tabular}
\end{table}

\begin{figure}[t]
\centering
\includegraphics[width=\columnwidth]{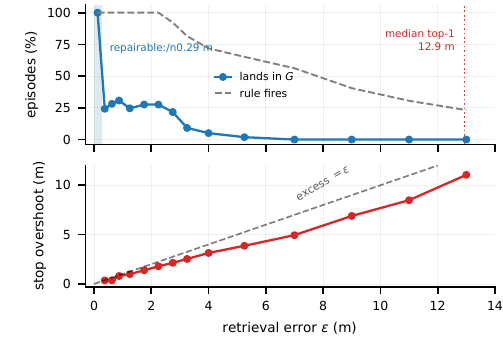}
\caption{Retrieval error becomes stopping error. Top: fraction of the $130$ RxR demonstrations that land inside $G$ (solid) and that fire at all (dashed), when the goal is displaced by a prescribed geodesic error $\varepsilon$ along real same-scene candidate directions, at $c=1$; the shaded band is the $0.29$~m horizon at which half the landings are lost. Bottom: mean overshoot $d_{\rm stop}-\tau$ over early triggers against the bound $\varepsilon$; the measured values stay below it because only the component along the approach converts to overshoot. The dotted line marks the median top-$1$ retrieval error of Table~\ref{tab:cues}.}
\label{fig:bridge}
\end{figure}

\textbf{What a retrieval error costs at the stop.} The rest of this section audits the stopping rule on trajectories whose goal is known, so the two halves of the audit need a bridge. We build one on the same $130$ RxR demonstrations that have a correct stop and a same-scene candidate pool: for each, displace the goal along the geodesic toward a real candidate by a prescribed arc length $\varepsilon$, recompute the per-frame estimate, and record the first trigger of $c\dhat\le\tau$ at $c=1$ (Figure~\ref{fig:bridge}). Landing falls from $100\%$ at $\varepsilon=0$ to $24$--$31\%$ for $\varepsilon\in[0.4,2.3]$~m, to $5.1\%$ at $4$~m, and to zero beyond $7$~m; the rule also falls silent rather than firing wrongly, still triggering on $72\%$ of draws at $4$~m but only $23\%$ at $13$~m. The overshoot is the error itself: the stop lands $0.36$~m outside at $\varepsilon=0.4$ and $2.53$~m outside at $\varepsilon=3.25$, tracking $\varepsilon$ from below as the triangle inequality requires ($d_{\rm stop}-\tau\le\varepsilon$). Since $\tau$ is first crossed at $t^\ast$, any optimistic error of $\varepsilon$ leaves the agent $\varepsilon$ outside the region, so the repairable horizon is $0.29$~m, under a tenth of the $3$~m radius: half the landing rate is gone there. The measured retrieval error is $44\times$ that horizon (median top-$1$ $12.9$~m; over uniform candidate draws $14.9$~m, where $1.9\%$ land and $20\%$ fire), which is why no threshold scale rescues it.

\subsection{Official stopping metrics and the decision boundary}

We re-evaluated all trajectories with strict $d<3$ m success and SPL numerator $S_0=\geo(x_1,\goal)$. Table~\ref{tab:official} reports official metrics as integer stop counts; the SR column is the \emph{estimated} argmin success, and the loss column counts oracle-success/estimate-failure episodes, with zero per-episode identity deviation in all tiers. Table~\ref{tab:scale} sweeps the threshold scale: SR rises monotonically in $c$ here and the failure mode flips from premature firing to missed stopping as $c$ crosses $1$, but monotonicity is an observation about these trajectories, not a law (Proposition~\ref{prop:band}). Scale underestimation is a stop-rule failure, not a ranking failure.

\begin{table*}[t]
\centering
\caption{Official-metric stop analysis as integer counts. SR is the estimated argmin success; loss counts oracle-success/estimate-failure episodes. AUC values predict a successful argmin stop; higher is better. An entry is omitted when all stops succeed.}
\label{tab:official}
\footnotesize
\begin{tabular}{lcccccccc}
\toprule
Backend / front end & $n$ & SR (est) & loss & SPL & AUC$(\gamma)$ & AUC$(\rho)$ & AUC$(-\mathrm{RMSE})$ \\
\midrule
Habitat/ICP $a=0$ & $154$ & $149/154$ & $3$ & $0.886$ & $0.617$ & $0.948$ & $0.827$ \\
Habitat/ICP $a=0.01$ & $155$ & $149/155$ & $4$ & $0.890$ & $0.338$ & $0.875$ & $0.712$ \\
Habitat/ICP $a=0.05$ & $149$ & $142/149$ & $5$ & $0.891$ & $0.355$ & $0.874$ & $0.620$ \\
PyBullet/ICP $a=0$ & $60$ & $58/60$ & $2$ & $0.907$ & $0.517$ & $1.000$ & $0.983$ \\
PyBullet/ICP $a=0.01$ & $59$ & $59/59$ & $0$ & $0.952$ & -- & -- & -- \\
PyBullet/ORB $a=0.01$ & $40$ & $40/40$ & $0$ & $0.938$ & -- & -- & -- \\
\bottomrule
\end{tabular}
\end{table*}

\begin{table}[t]
\centering
\caption{Scale sweep of the causal threshold rule on the Habitat $a=0$ tier ($n=154$, oracle $152/154$). Early = stopped before first success-region entry; late = stopped after it. All counts are trigger events with no fallback.}
\label{tab:scale}
\footnotesize
\begin{tabular}{lcccc}
\toprule
$c$ & stopped successes & early & late & SPL \\
\midrule
$0.87$ & $20/154$ & $130$ & $11$ & $0.130$ \\
$1.00$ & $129/154$ & $18$ & $24$ & $0.838$ \\
$1.15$ & $146/154$ & $2$ & $140$ & $0.945$ \\
\bottomrule
\end{tabular}
\end{table}

The boundary theorem is valid but conservative: zero violations wherever it applies, coverage $38.2\%$ at Habitat $a=0$ and $16.7\%$ at PyBullet $a=0$, and $\gamma$ underperforms global $\rho$ and $-\mathrm{RMSE}$ wherever both are defined. The cross-renderer comparison is descriptive: PyBullet ICP drifts $5.56\%$ against Habitat's $1.92\%$ while $\rho$ moves only from $0.9434$ to $0.9380$, and with six overlapping episode IDs it is not a paired experiment.

\subsection{Goal error dominates under the measured configuration}

Table~\ref{tab:asym} decomposes the closed loop on R2R. Replacing the true goal with a retrieved goal removes $0.679$ of $\rho$ and $0.42$ of SR, while replacing true positions with VO positions costs $0.051$ of $\rho$; under the measured configurations goal error is the larger loss source. The noise scan finds $\rho=0.6$ at goal noise $3.51$~m and at odometry noise $1.72$~m; these are controlled sensitivities, not the observed error distribution.

\begin{table}[t]
\centering
\caption{Error-source decomposition on R2R val-unseen. Success is judged against the true goal.}
\label{tab:asym}
\footnotesize
\begin{tabular}{lcc}
\toprule
Setting & $\rho$ & SR \\
\midrule
True goal, GT position & $0.9585$ & $1.000$ \\
True goal, VO position & $0.9079$ & $0.970$ \\
Retrieved goal, GT position & $0.2798$ & $0.585$ \\
Retrieved goal, VO position & $0.2701$ & $0.585$ \\
PyBullet: true goal, VO position & $0.9495$ & $1.000$ \\
PyBullet: retrieved goal, VO position & $0.3059$ & $0.667$ \\
\bottomrule
\end{tabular}
\end{table}

\subsection{Causal stopping on fixed RxR rollouts}

We finally test the stopping rules on RxR demonstration rollouts with rendered observations and navigation-mesh geodesics. The native demonstration stop has SR $1.000$ by construction and SPL $0.253$; the earliest successful frame reaches SPL $0.335$. A grounding-based causal rule that stops at the first frame whose observation matches the text-retrieved endpoint gives SR $0.906$ and SPL $0.230$, with $90.6\%$ of stops late; fusing the initial observation lowers SR to $0.807$ (SPL $0.208$) and the observation-only rule to $0.784$ (SPL $0.202$), each an equal-weight macro-average over four scenes ($11/8/6/8$ episodes). This negative result locates the bottleneck in actual trajectories and prevents the offline argmin from being read as a deployable policy. These are human demonstrations, not a learned policy's rollouts. For the shared linear scorer the consensus direction attains the largest mean cosine $0.1175$ with no violation, and per-scene oracle scoring reaches $\rho=0.7849$: geometry supplies a usable scale once the goal is known, but this constrains shared linear scores only.

\subsection{Robustness across scenes and on closed-loop rollouts}
\label{sec:res-robust}

\textbf{Second scene dataset.} On five HSSD~\cite{khanna2024hssd} scenes ($100$ episodes, recomputed meshes) depth-ICP succeeds everywhere with median RMSE $15.5$~cm and drift $1.6\%$. The argmin identity loses one episode ($100\to99$), scale at $c=0.87$ still costs nothing, and rank scrambling costs the prediction ($\mathrm{SR}=0.71$ at $10\%$, $0.46$ at $35\%$).

\begin{table}[t]
\centering
\caption{Ledger across tiers (upper) and STOP replay on the $13$ follower rollouts (lower). Success is judged on navmesh geodesics; the rule input is the exported estimated Euclidean distance. \emph{fires}: episodes where the rule triggers at all; \emph{lands}: its own stop frame is inside $G$; pure SR credits only landings, mixed SR lets the native STOP take over \emph{only} when the rule is silent; shift is the mean stop-frame difference against the native stop.}
\label{tab:hssd}
\footnotesize
\setlength{\tabcolsep}{1.2pt}
\begin{tabular}{lcccccc}
\toprule
Tier / rule & $n$ & $\mathrm{SR}_{\mathrm{or}}$ & $\mathrm{SR}_{\mathrm{est}}$ & reach & wrong & $O_p$ \\
\midrule
MP3D, human & $154$ & $152/154$ & $149/154$ & $152$ & $3$ & $0.951$ \\
HSSD, demo & $100$ & $100/100$ & $99/100$ & $100$ & $1$ & $0.974$ \\
Follower, geo. & $13$ & $10/13$ & $6/13$ & $10$ & $4$ & $0.69$ \\
\midrule
STOP replay rule & fires & lands & pure SR & mixed SR & shift & \\
\midrule
Native STOP & $13$ & $10$ & $10/13$ & $10/13$ & $0$ & \\
Offline argmin & $13$ & $6$ & $6/13$ & $6/13$ & $-3.4$ & \\
Threshold $c{=}0.87$ & $4$ & $2$ & $2/13$ & $10/13$ & $-2.5$ & \\
Threshold $c{=}1.00$ & $2$ & $0$ & $0/13$ & $10/13$ & $-1.0$ & \\
Threshold $c{=}1.15$ & $0$ & $0$ & $0/13$ & $10/13$ & -- & \\
\bottomrule
\end{tabular}
\end{table}

\textbf{The follower loss is a slack bound, not a slack identity.} On $13$ valid rollouts the per-episode SR identity of \eqref{eq:sr_id} holds with zero deviation from the integer counts: ten episodes reach the success region, four stop outside ($10/13\to6/13$), and exactly those four satisfy $d_{\min}<\tau$ and $\Delta\ge\tau-d_{\min}$, which is the observed stop failure itself.

\textbf{STOP replay: fires, landings, fallbacks.} The lower half of Table~\ref{tab:hssd} separates three quantities that an earlier draft of ours conflated, and it carries a correction: our summary code truncated trigger fractions to zero, so we reported that the threshold \emph{never} fires; it does. At $c=0.87,1.00,1.10,1.15$ the threshold fires on $4,2,1,0$ of the $13$ rollouts and lands its stop inside $G$ on $2,0,0,0$, so it is silent only at $c\ge1.15$. At $c=1.00$ the two fires are the two never-entered episodes (11 and 19), where the native stop also fails, and the mixed rule recovers $10/13$ at $c=0.87$ because nine episodes fall back. Against the native stop, which is right on ten episodes, no tested scale rescues a single episode, and at $c\ge0.93$ the rule harms all ten.

Proposition~\ref{prop:band} reproduces these landings exactly. $C(\tau)$ is nonempty on $6$ of $13$ episodes, precisely the six whose argmin stop lands inside $G$ (the emptiness criterion of consequence~(ii)), and the union reproduces the landing count at all eight scales we swept. On the six feasible episodes the admissible band is narrow, $2.8$--$6.6\%$ of $c$ in relative width (e.g.\ $[0.830,0.883]$), and the six bands are mutually disjoint (lowest start $0.409$, highest end $0.883$). No single global scale serves all episodes, so the deployable requirement is per-episode scale estimation, not a tuned constant.

SPL is not tabulated: with the standard clamp it equals SR here ($0.769$ native, $0.462$ argmin), because follower travel is straight-line and shorter than the geodesic, so the clamp binds on every success.

\textbf{Learned-policy rollouts.} We also audited trajectories from a policy we trained, since the released VLN-CE checkpoints were not obtainable from our host: a compact CNN--BiGRU over RGB and instruction tokens with four actions and a progress head that never sees the goal, the navmesh or the true distance. Cloning the public R2R-CE dump ($61$ rooms, off-domain renders) gives $5.7\%$ SR; imitating a navmesh expert in our renderer gives $24.0\%$ on $400$ held-out episodes of the six rooms it trained on and $0.5\%$ on the five unseen ones, so the audit is conditional on in-sample navigation. On those $400$ episodes ($272$ never entered, $96$ correct) the native trigger stops $263$ times and lands $96$; $c\dhat\le\tau$ fires earlier, lands at most $34$, rescues at most $3$ native hits and destroys $62$--$90$, and only offline argmin helps ($24.0\%\to26.0\%$). With $\dhat$ in place of $d$, Proposition~\ref{prop:band} gives $C(\tau)\neq\emptyset$ on $105$ episodes with median relative width $27.6\%$ and an empty intersection, while per-scene calibration now \emph{costs} eleven points out of fold ($21.0\%\to9.5\%$): the error of a learned $\dhat$ is episode-specific, so the per-episode scale must be estimated online from the estimate itself.

\textbf{Scope and alignment caveat.} These rollouts carry no language, so only the geometric half of the pipeline is claimed to transfer. The single SE(3) transform is fitted on the full trajectory, so the rule input at frame $t$ carries information from future frames: this is a replay, not a deployment. The policy above is ours, not a published agent, and is used only to ask whether the stopping conclusions survive a learned $\dhat$.

\section{Conclusion and Limitations}
\label{sec:conclusion}

We asked which errors change the stop decision of a vision-and-language navigator. The answer separates three regimes. An endpoint cue that is not retrievable cannot support a stop rule; here the failure is partly structural, since $13$ of the $32$ candidate pools contain no feasible endpoint, and an explicit-landmark paraphrase does not rescue retrieval. Given a trajectory, SR and SPL losses are exact frame-level identities: monotone localization error preserves the offline argmin stop, while a threshold under $13\%$ scale underestimation collapses stopped successes from $129/154$ to $20/154$ because it fires in the $3$--$3.45$~m band. On follower rollouts the offline argmin fires on all thirteen, early-stops four, and drops SR from $10/13$ to $6/13$; the threshold fires on $4,2,1,0$ episodes and lands on $2,0,0,0$, so it rescues nothing and harms ten at $c\ge0.93$. The exact scale set $C(\tau)$ explains both: it is empty precisely when the estimated argmin falls outside the success region, and on the six feasible rollouts it is a narrow band with no common intersection, so a single global threshold cannot be calibrated to serve all episodes.

The paper is therefore a stop-failure audit on fixed trajectories, and its recommendation is narrow: use the identities, the $T_c$ taxonomy and the correct-stop scale set to audit any STOP module, report fires, landings and fallback policy separately, and treat threshold evaluations without a declared no-trigger policy as incomplete. A learned policy (Section~\ref{sec:res-robust}) does not soften this: with a network-supplied $\dhat$ the threshold rule lands at most $34$ of $400$ episodes, never beats the native trigger, and loses eleven points under scene-level calibration, because the scale error is per episode and not per scene. A trained VLN-CE policy would change the trajectory source, not the measurement. Other limits: the in-house policy is not a published agent and the audit is conditional on in-sample navigation, the follower is a programmatic stand-in, replay poses are aligned over the full trajectory, candidate goals come from other episodes, and the transferred experiments carry no language.

\bibliographystyle{IEEEtran}
\bibliography{references}

\end{document}